\pdfoutput=1
\documentclass[11pt,a4paper]{article}

\usepackage[a4paper,margin=21mm]{geometry}
\usepackage{mathptmx}
\usepackage[T1]{fontenc}
\usepackage{microtype}
\usepackage{amsmath,amssymb,amsthm,mathtools}
\usepackage{graphicx}
\usepackage{booktabs,tabularx,array}
\usepackage{caption}
\usepackage{xcolor}
\usepackage[authoryear,round]{natbib}
\usepackage{fancyhdr}
\usepackage{hyperref}

\definecolor{linkblue}{RGB}{20, 64, 110}

\hypersetup{
  colorlinks=true,
  linkcolor=linkblue,
  citecolor=linkblue,
  urlcolor=linkblue
}

\newcommand{\indep}{\perp\!\!\!\perp}

\title{\vspace{-1.2cm}\textbf{\Large From Correlation to Causation in Educational Data Analysis}\\[0.25em]
\normalsize\textit{What Each Step Can and Cannot Tell Us}}
\author{\normalsize Dong Chenxi\\
\small Department of Mathematics and Information Technology\\
\small The Education University of Hong Kong}
\date{\normalsize December 2026}

\begin{document}
\maketitle
\thispagestyle{plain}

\begin{abstract}
\noindent Schools and universities hold large amounts of observational data, such as student records, survey responses, and logs from learning platforms. Analysts often use one such table to answer two different questions: which features predict an outcome, and how the outcome would change if a feature were changed. We organize the analysis into three steps, each of which answers its own question. Step~1 describes the marginal association between a feature and the outcome, using Pearson correlation or, equivalently, univariate regression. Step~2 estimates the association after adjusting for observed covariates, first with linear regression through Frisch--Waugh--Lovell (FWL) partialling-out and then with double/debiased machine learning (DML), which fits the covariate relationships flexibly on held-out folds. Step~3 states the causal graph and identification assumptions under which an adjusted slope can be read as the effect of an intervention. In a simulated cohort where one extra weekly study hour raises exam scores by $\theta_0 = 2.00$ points, the marginal slope targets $5.00$, the linear-adjusted slope $3.44$, and DML $2.00$; all three targets are derived in closed form. Over $100$ Monte Carlo cohorts, $92\%$ of DML confidence intervals cover the true value, compared with $0\%$ for both linear estimators. An unbiased average slope can still mask diminishing returns at higher study levels. A second simulation builds three data-generating processes that respect temporal order (prior motivation as a confounder, later motivation as a mediator, and unmeasured prior preparation) yet produce the same joint distribution $P(W, X, Y)$. Their causal effects are $+2.00$, $+5.00$, and $0.00$, so the same estimates can be correct, incomplete, or misleading depending on the graph. The paper is written as a tutorial for educational researchers and ends with a reporting checklist that keeps the three questions apart in empirical work.
\end{abstract}

\noindent\textbf{\small Keywords:} {\small causal inference; observational data; educational data analysis; tutorial; learning analytics; double machine learning; confounding; Monte Carlo simulation}

\section{Introduction}

Consider a university committee with records for $2{,}000$ first-year students: weekly study-time logs, a motivation scale, and final exam scores. The committee asks two questions that sound similar but require different tools. The first is predictive: which students are likely to struggle? The second is causal: if the university expands structured study time by one hour per week, how much will exam scores rise? An observational table answers the first question well. It answers the second only when statistical adjustment is paired with assumptions that the table itself cannot test.

Institutional records such as grades, attendance, surveys, and online activity logs make up much of the data in educational research \citep{kuzilek2017open,romero2020educational}. Randomized trials are the natural choice when an intervention can be assigned cleanly, for example an offer of student coaching \citep{bettinger2014effects}. Often, though, researchers start from observational tables. Field trials can clash with teaching schedules \citep{troyer2022gold}, and withholding an existing support service raises ethical problems that testing a new offer does not \citep{davies2022research,murnane2011methods}. Some central variables, including socioeconomic background, gender, and prior schooling, cannot be randomized at all \citep{holland1986statistics}. Describing how they relate to achievement, and finding modifiable channels that could narrow the resulting gaps, still matters for policy \citep{vanderweele2014causal,lundberg2024gap}.

Educational data mining and learning analytics, meanwhile, rely heavily on predictive models \citep{romero2020educational}. Gradient boosting and neural networks predict dropout or course failure well, and explainable AI methods show which inputs a fitted model relies on \citep{tiukhova2024explainable}. Prediction and effect estimation, however, are different goals \citep{shmueli2010explain,mullainathan2017machine,athey2017beyond}. Suppose a platform records study time in both hours and minutes. A tree model can split on either column with no loss of accuracy, so feature-importance or deletion scores may credit one column and ignore the other \citep{strobl2008conditional,aas2021explaining,williamson2023general}. The problem remains without duplicate columns: knowing that students who log in often get higher grades does not tell an adviser whether requiring more logins would raise grades.

The general question we address is: \textit{given an observational dataset and an outcome, what can we learn about how each feature relates to that outcome, and under what assumptions can these relationships be read causally?}

We break this question into three research questions, one for each step an analyst takes on the way from raw records to policy advice. Each step answers a question that is useful in its own right; problems arise when the answer to one is read as the answer to another. We write for applied researchers in education and present each step as a tutorial, with closed-form targets, simulations, and a reporting checklist.
\begin{itemize}
  \setlength{\itemsep}{2pt}
  \item \textbf{RQ1 (Marginal association):} How strongly do a focal feature $X$ and an outcome $Y$ co-vary in the raw data?
  \item \textbf{RQ2 (Adjusted association):} After adjusting for background covariates $W$, how large and precise is the association, and is a single linear slope adequate?
  \item \textbf{RQ3 (Causal interpretation):} Under what assumptions can the adjusted association be read as the interventional effect $\mathbb{E}[Y \mid do(X = x)]$?
\end{itemize}

RQ1 describes raw co-variation. This is useful for screening and description, but it mixes the effect of $X$ with background differences in $W$. For RQ2, we show that linear control for $W$ (RQ2a) removes only part of this mixing when the background relationships are curved, and that cross-fitted DML (RQ2b) removes the rest. We also show that an unbiased average slope can hide diminishing returns. For RQ3, we show that removing observed confounding does not settle causal direction or unmeasured confounding, so identification has to come from theory and study design rather than from the estimator. Section~2 reviews related work, Section~3 sets out the notation, Section~4 derives each step (proofs in Appendix~A), Sections~5 and~6 check the estimation and identification results in two simulations, and Section~7 turns the results into a reporting checklist.

\section{Related Work}

\textbf{Prediction and explanation in educational data.}
Statistics has long separated predictive accuracy from explanatory or causal inference \citep{shmueli2010explain}, a distinction now central to applied machine learning \citep{mullainathan2017machine,athey2017beyond}. Predictive learners minimize out-of-sample error; estimating a feature's contribution requires an explicit \textit{estimand} (the population quantity a study aims to learn) and valid uncertainty quantification. In learning analytics, post-hoc attribution tools such as SHapley Additive exPlanations (SHAP) summarize how a fitted model uses its inputs \citep{lundberg2017unified,tiukhova2024explainable}, not what happens under an intervention.

\textbf{Partialling-out and double machine learning.}
\citet{frisch1933partial} and \citet{lovell1963seasonal} showed that multivariate OLS equals a regression of outcome residuals on regressor residuals after linear projection onto controls. \citet{robinson1988root} extended this partialling-out idea to partially linear models with unknown nonlinear background functions. Double/debiased machine learning (DML) adds orthogonalized residual equations and sample splitting (cross-fitting) so flexible learners can estimate background curves while preserving valid inference \citep{chernozhukov2018double,vansteelandt2022assumption}. For our purposes, DML can be viewed as FWL in which the straight-line fits are replaced by learned curves evaluated out of fold.

\textbf{Causal graphs and identification.}
Directed acyclic graphs (DAGs) encode domain assumptions about three roles a covariate $W$ can play \citep{pearl2009causality,hernan2020causal,weidlich2024causal}: a \textit{confounder} (a common cause of $X$ and $Y$), a \textit{mediator} (a variable lying on the causal path from $X$ to $Y$), or a \textit{collider} (a variable caused by both $X$ and $Y$, such as joining an honors club because of both high study effort and high grades). Adjusting for $W$ removes bias when it is a confounder, blocks part of the effect when it is a mediator, and creates spurious bias when it is a collider \citep{cinelli2022crash}.

\textbf{Educational mechanisms.}
Our running illustration uses motivation, study time, and exam performance. Situated expectancy-value theory places motivational beliefs upstream of task effort and persistence \citep{wigfield2000expectancy,eccles2020expectancy}, while time-use studies document positive but heterogeneous links between study time and grades \citep{stinebrickner2008causal,cooper2006does}. These findings inform the variables in our simulations, in particular the timing of measurements and the diminishing returns to study time.

\section{Setup and Notation}

To keep the move from raw records to causal claims transparent, we first separate three objects that applied work often conflates: unknown population functions, finite-sample estimates, and residuals. Consider a sample of $n$ independent students $\{(W_i, X_i, Y_i)\}_{i=1}^{n}$ drawn from a joint distribution $P(W, X, Y)$. Keep the outcome $Y$ fixed and examine one focal feature $X$ at a time, with $W$ denoting the chosen background covariates. To study another column in a multi-feature table, one rotates which column plays the role of $X$ and updates $W$ accordingly. In our running illustration, $W$ is scalar motivation so every adjustment can be plotted directly; the formulas carry over to a vector of controls.

We model nonlinear confounding with a \textit{partially linear model}, which is linear in the focal feature $X$ but allows arbitrary nonlinear relationships with the background covariates $W$:
\begin{align}
  X_i &= m(W_i) + \eta_i, & \mathbb{E}[\eta_i \mid W_i] &= 0, \label{eq:dgp_x}\\
  Y_i &= \theta_0 X_i + h(W_i) + \varepsilon_i, & \mathbb{E}[\varepsilon_i \mid X_i, W_i] &= 0. \label{eq:dgp_y}
\end{align}
Here $\theta_0$ is the target structural effect of $X$ on $Y$ holding $W$ fixed, $m(W) = \mathbb{E}[X \mid W]$ is the average focal feature given $W$, and $h(W)$ is the direct effect of $W$ on $Y$. Hats mark sample fits ($\hat{m}, \hat{\ell}$) and tildes mark \textit{residuals} after removing $W$: $\tilde{X}_i = X_i - \hat{m}(W_i)$ and $\tilde{Y}_i = Y_i - \hat{\ell}(W_i)$, where $\ell(W) = \mathbb{E}[Y \mid W]$ is the average outcome given $W$.

\begin{table}[!htbp]
\centering
\caption{Minimal notation. Hats mark sample estimates; tildes mark residuals after removing $W$.}
\label{tab:notation}
\begin{tabularx}{\linewidth}{@{}lX@{}}
\toprule
\textbf{Symbol} & \textbf{Meaning} \\
\midrule
$Y, X, W$ & Target outcome (exam score), focal feature (weekly study hours), and covariate(s) (motivation). \\
$\theta_0$ & True structural effect of a one-unit increase in $X$ holding $W$ fixed. \\
$m(W),\, \ell(W)$ & Population conditional means $\mathbb{E}[X \mid W]$ and $\mathbb{E}[Y \mid W]$; auxiliary (nuisance) curves. \\
$h(W)$ & Direct (possibly nonlinear) effect of $W$ on $Y$ in \eqref{eq:dgp_y}. \\
$\eta,\; \varepsilon$ & Unobserved structural errors with $\mathbb{E}[\eta \mid W] = 0$ and $\mathbb{E}[\varepsilon \mid X, W] = 0$. \\
$\tilde{X}_i,\; \tilde{Y}_i$ & Sample residuals after removing $W$: $\tilde{X}_i = X_i - \hat{m}(W_i)$ and $\tilde{Y}_i = Y_i - \hat{\ell}(W_i)$. \\
$\hat{\beta}_{\mathrm{marg}},\, \hat{\beta}_{\mathrm{OLS}},\, \hat{\theta}_{\mathrm{DML}}$ & Marginal, linear-adjusted, and cross-fitted DML slope estimators. \\
$P(Y \mid X, W)$ & Observational conditional distribution (input to RQ1 and RQ2). \\
$\mathbb{E}[Y \mid do(X = x)]$ & Interventional expectation when $X$ is set to $x$ (target of RQ3). \\
\bottomrule
\end{tabularx}
\end{table}

Table~\ref{tab:notation} lists the symbols, and Table~\ref{tab:ladder} summarizes the three steps. Moving from RQ1 to RQ2a and RQ2b reduces \textit{estimation bias} within the observed distribution $P(Y \mid X, W)$. Moving from RQ2b to RQ3 changes no estimator; what changes is that the conclusion now rests on causal assumptions that the data cannot check.

\begin{table}[!htbp]
\centering
\caption{The three steps. Each step answers a different question and leaves different sources of bias unaddressed.}
\label{tab:ladder}
\begin{tabularx}{\linewidth}{@{}l>{\raggedright\arraybackslash}p{3.8cm}>{\raggedright\arraybackslash}p{3.0cm}>{\raggedright\arraybackslash}p{3.0cm}X@{}}
\toprule
\textbf{Step} & \textbf{Core question} & \textbf{Estimator} & \textbf{Removes} & \textbf{Leaves} \\
\midrule
RQ1 & How strongly do $X$ and $Y$ co-vary? & Pearson $r \equiv$ univariate OLS & Nothing (descriptive baseline) & All confounding, mediation, selection \\
\addlinespace[2pt]
RQ2a & What remains after linear adjustment for $W$? & Multivariate OLS $\equiv$ FWL & Linear part of $m(W), h(W)$ & Nonlinear confounding \\
\addlinespace[2pt]
RQ2b & What remains after flexible adjustment for $W$? & Cross-fitted DML & Linear and nonlinear confounding by $W$ & Unmeasured confounding; causal identification \\
\addlinespace[2pt]
RQ3 & When is the adjusted slope causal? & DAG + backdoor adjustment & No new estimator; adds assumptions & Untestable external assumptions \\
\bottomrule
\end{tabularx}
\end{table}

\section{From Association to Causation: Theory}

We now take the rows of Table~\ref{tab:ladder} in order. All three estimation steps (RQ1, RQ2a, and RQ2b) use the same residual-on-residual slope:
\begin{equation}
  \hat{\theta} = \frac{\sum_{i=1}^{n} \tilde{X}_i\,\tilde{Y}_i}{\sum_{i=1}^{n} \tilde{X}_i^2}. \label{eq:master}
\end{equation}
The steps differ only in how the residuals $(\tilde{X}_i, \tilde{Y}_i)$ are formed: subtracting sample means (RQ1), subtracting straight-line fits on $W$ (RQ2a), or subtracting cross-fitted nonlinear fits on $W$ (RQ2b).

\subsection{RQ1: Marginal Association}

We begin with the raw table, using no background covariates. Setting $\tilde{X}_i = X_i - \bar{X}$ and $\tilde{Y}_i = Y_i - \bar{Y}$ in \eqref{eq:master} yields the univariate OLS slope, which equals the sample Pearson correlation $r_{XY}$ rescaled by the ratio of standard deviations $s_Y/s_X$:
\begin{equation}
  \hat{\beta}_{\mathrm{marg}} = \frac{\widehat{\mathrm{Cov}}(X, Y)}{\widehat{\mathrm{Var}}(X)} = r_{XY}\,\frac{s_Y}{s_X}. \label{eq:marg}
\end{equation}
Their $t$-statistics and $p$-values are also identical (Appendix~A.1). In the population, substituting \eqref{eq:dgp_x}--\eqref{eq:dgp_y} into $\beta_{\mathrm{marg}} = \mathrm{Cov}(X, Y)/\mathrm{Var}(X)$ gives the omitted-variable bias formula (Appendix~A.2):
\begin{equation}
  \beta_{\mathrm{marg}} = \theta_0 + \frac{\mathrm{Cov}\!\left(m(W), h(W)\right)}{\mathrm{Var}(X)}. \label{eq:ovb}
\end{equation}
Equation~\eqref{eq:ovb} shows what the raw slope does and does not measure. It correctly describes how exam scores differ between students who study different amounts. If motivated students both study longer and score higher for reasons unrelated to study time, however, $\hat{\beta}_{\mathrm{marg}}$ attributes the motivational advantage to study time. Separating the two requires adjusting for $W$.

\subsection{RQ2a: Linear Adjustment and FWL}

The standard remedy controls linearly for $W$ by fitting $Y_i = \alpha + \theta X_i + \gamma W_i + e_i$. By the Frisch--Waugh--Lovell (FWL) theorem \citep{frisch1933partial,lovell1963seasonal}, the OLS slope $\hat{\beta}_{\mathrm{OLS}}$ is given by the same formula \eqref{eq:master} once the sample means are replaced by straight-line predictions from $W$ (Appendix~A.3):
\begin{equation}
  \tilde{X}_i = X_i - \hat{m}_{\mathrm{lin}}(W_i), \qquad
  \tilde{Y}_i = Y_i - \hat{\ell}_{\mathrm{lin}}(W_i). \label{eq:fwl}
\end{equation}
For student $i$, $\tilde{X}_i$ and $\tilde{Y}_i$ measure how much more (or less) the student studied and scored than a straight line predicts for someone with motivation $W_i$.

To see what bias remains when the true background curves bend, split $m(W)$ and $h(W)$ into their best linear approximations plus orthogonal nonlinear remainders:
\begin{equation}
  m(W) = m_{\mathrm{lin}}(W) + m_{\perp}(W), \qquad
  h(W) = h_{\mathrm{lin}}(W) + h_{\perp}(W), \label{eq:decomp}
\end{equation}
with $\mathrm{Cov}(W, m_{\perp}(W)) = \mathrm{Cov}(W, h_{\perp}(W)) = 0$. Linear partialling-out removes $m_{\mathrm{lin}}$ and $h_{\mathrm{lin}}$, leaving only the nonlinear remainders in the population slope:
\begin{equation}
  \beta_{\mathrm{OLS}} = \theta_0 + \frac{\mathrm{Cov}\!\left(m_{\perp}(W), h_{\perp}(W)\right)}{\mathrm{Var}\!\left(m_{\perp}(W)\right) + \sigma_\eta^2}. \label{eq:ols_bias}
\end{equation}
Equation~\eqref{eq:ols_bias} shows where linear adjustment stops working: a straight line removes the linear trend in $W$ but leaves any shared curvature in both $\tilde{X}$ and $\tilde{Y}$. Removing that curvature requires fitting the background curves flexibly.

\subsection{RQ2b: Double/Debiased Machine Learning}

Simply plugging a machine-learning fit $\hat{h}(W)$ into $Y_i = \theta X_i + \hat{h}(W_i) + e_i$ fails for two reasons \citep{chernozhukov2018double}: (i) \textit{regularization bias}, because ML algorithms apply penalties that shrink $\hat{h}(W)$ toward simpler shapes, and this bias carries over into $\hat{\theta}$; and (ii) \textit{overfitting bias}, because evaluating $\hat{h}(W_i)$ on the same students used to train it correlates the fitted curve with the random error $\varepsilon_i$.

DML addresses both problems by combining Robinson's \citeyearpar{robinson1988root} subtraction with $K$-fold cross-fitting. Taking conditional expectations given $W_i$ in \eqref{eq:dgp_y} gives $\ell(W_i) = \theta_0 m(W_i) + h(W_i)$. Subtracting this identity from \eqref{eq:dgp_y} cancels the unknown function $h(W_i)$:
\begin{equation}
  Y_i - \ell(W_i) = \theta_0\bigl(X_i - m(W_i)\bigr) + \varepsilon_i. \label{eq:robinson}
\end{equation}
Here $m(W)$ and $\ell(W)$ are called \textit{nuisance functions}: auxiliary curves we must estimate to clear away confounding, even though $\theta_0$ is our primary target. In practice, we split the sample into $K$ folds. For each fold $k$, we train flexible learners $\hat{m}^{(-k)}$ and $\hat{\ell}^{(-k)}$ on the other $K - 1$ folds and predict out-of-fold for every student $i$ in fold $k$:
\begin{equation}
  \tilde{X}_i = X_i - \hat{m}^{(-k(i))}(W_i), \qquad
  \tilde{Y}_i = Y_i - \hat{\ell}^{(-k(i))}(W_i). \label{eq:dml_resid}
\end{equation}
Plugging \eqref{eq:dml_resid} into \eqref{eq:master} yields $\hat{\theta}_{\mathrm{DML}}$. Writing $\hat{\varepsilon}_i = \tilde{Y}_i - \hat{\theta}_{\mathrm{DML}}\tilde{X}_i$, its heteroskedasticity-robust variance is
\begin{equation}
  \widehat{\mathrm{Var}}(\hat{\theta}_{\mathrm{DML}}) = \frac{\sum_{i=1}^{n} \tilde{X}_i^2\,\hat{\varepsilon}_i^2}{\bigl(\sum_{i=1}^{n} \tilde{X}_i^2\bigr)^2}, \qquad
  \widehat{\mathrm{SE}}(\hat{\theta}_{\mathrm{DML}}) = \sqrt{\widehat{\mathrm{Var}}(\hat{\theta}_{\mathrm{DML}})}. \label{eq:dml_var}
\end{equation}
Equation~\eqref{eq:robinson} is \textit{Neyman orthogonal}: small errors in $\hat{m}$ and $\hat{\ell}$ do not bias $\hat{\theta}_{\mathrm{DML}}$ to first order (Appendix~A.4), and cross-fitting prevents overfitting to the estimation sample. In short, DML is FWL with learned curves and out-of-fold residuals.

Two limits of RQ2b matter before we turn to causal claims. First, DML adjusts only for \textit{observed} $W$; unmeasured confounders still bias $\hat{\theta}_{\mathrm{DML}}$. Second, \eqref{eq:master} summarizes the relationship with one slope. When the effect of $X$ varies across its range (e.g., diminishing returns), $\hat{\theta}_{\mathrm{DML}}$ estimates a weighted average of local slopes across students \citep{vansteelandt2022assumption}, so local contrasts should be checked alongside it.

\subsection{RQ3: Causal Identification}

Even an unbiased DML estimate still describes the observational distribution $P(Y \mid X, W)$; nothing in \eqref{eq:master}--\eqref{eq:dml_var} refers to an intervention. Let $Y_i(x)$ denote student $i$'s \textit{potential outcome}, the exam score student $i$ would earn if study time were set to $x$. Moving from RQ2b to RQ3 requires a DAG justified by subject-matter knowledge. Here the DAG places $W$ before $X$ and $Y$, so the only \textit{backdoor path} (a non-causal path linking $X$ and $Y$ through a shared cause) is $X \leftarrow W \to Y$. It also requires four identification assumptions \citep{pearl2009causality,hernan2020causal}:
\begin{enumerate}
  \setlength{\itemsep}{2pt}
  \item \textbf{Consistency and SUTVA:} Under the Stable Unit Treatment Value Assumption (SUTVA), the intervention on $X$ has no hidden versions (so $Y_i = Y_i(X_i)$ when $X_i = x$, e.g., clarifying whether an extra hour means active problem-solving or passive rereading), and one student's study time does not affect another student's score (no interference, such as curved grading competitions).
  \item \textbf{Conditional exchangeability:} $Y_i(x) \indep X_i \mid W_i$ for all $x$; among students with the same $W$, no unmeasured confounder $U$ jointly drives $X$ and $Y$.
  \item \textbf{Positivity (overlap):} $p(x \mid W = w) > 0$ across the relevant support of $W$, so students with different study hours exist at every motivation level and the estimate does not rest on extrapolation.
  \item \textbf{Structural form:} For a single slope estimand, $\mathbb{E}[Y - \theta_0 X \mid W]$ is additive in $W$; otherwise target the full dose--response curve $\mathbb{E}[Y \mid do(X = x)]$.
\end{enumerate}

Under Assumptions~1--3, averaging potential outcomes over $W$, conditioning on $X = x$ via exchangeability, and replacing $Y(x)$ with observed $Y$ via consistency yields the backdoor adjustment formula (also called the $g$-formula; Appendix~A.5):
\begin{equation}
  \mathbb{E}[Y \mid do(X = x)]
  = \mathbb{E}_W\!\bigl[\mathbb{E}[Y(x) \mid W]\bigr]
  = \mathbb{E}_W\!\bigl[\mathbb{E}[Y \mid X = x, W]\bigr]
  = \theta_0 x + \mathbb{E}[h(W)]. \label{eq:gformula}
\end{equation}
Thus each one-unit increase in assigned $X$ shifts expected $Y$ by $\theta_0$ under Assumption~4. Study~1 checks the estimation results (RQ1 $\to$ RQ2b), and Study~2 checks the identification results (RQ3).

\section{Simulation Study 1: Estimation (RQ1 $\to$ RQ2b)}

Motivation is unlikely to produce a U-shaped pattern in study time. A more plausible pattern is that effort and achievement rise steeply from low to moderate motivation and then level off, because weekly time is limited, other courses compete for it, and exams have ceilings \citep{eccles2020expectancy}. To build in this increasing, concave relationship, we generate a positive motivation index $W_i = 2^{Z_i}$ with $Z_i \sim \mathcal{N}(0, 1)$ (so $W_i > 0$ has population median $1$, and each doubling of $W_i$ adds one unit of $Z_i = \log_2 W_i$):
\begin{align}
  X_i &= 8 + 1.5\log_2 W_i + \eta_i, & \eta_i &\sim \mathcal{N}(0, 1), \label{eq:sim1_x}\\
  Y_i &= 55 + 2X_i + 6.5\log_2 W_i + \varepsilon_i, & \varepsilon_i &\sim \mathcal{N}(0, 3^2). \label{eq:sim1_y}
\end{align}
The true effect is $\theta_0 = 2.00$ points per weekly hour. Because $Z = \log_2 W \sim \mathcal{N}(0, 1)$, every population slope has an exact closed form:
\begin{equation}
  \mathrm{Var}(X) = 1.5^2 + 1 = 3.25, \qquad
  \mathrm{Cov}\!\left(m(W), h(W)\right) = 1.5(6.5) = 9.75. \label{eq:sim1_moments}
\end{equation}
By \eqref{eq:ovb}, $\beta_{\mathrm{marg}} = 2 + 9.75/3.25 = \mathbf{5.000}$. A linear regression on raw $W$ misses the concave bend of $\log_2 W$, leaving a fraction $q = 1 - \mathrm{Corr}(Z, W)^2 = 1 - (\ln 2)^2 / [e^{(\ln 2)^2} - 1] = 0.2211$ of the variance in $Z$ unexplained. By \eqref{eq:ols_bias}, $\beta_{\mathrm{OLS}} = 2 + 9.75q/(2.25q + 1) = \mathbf{3.439}$. DML learns the concave curves directly from $W$ (without being told the logarithm) and targets $\mathbf{2.000}$.

We evaluate one illustrative cohort ($n = 2{,}000$) and $B = 100$ Monte Carlo cohorts ($n = 1{,}000$ each). For DML, we fit the nuisance curves using five-fold cross-fitted natural cubic splines, a smooth nonparametric method with knots at sample quantiles. For OLS, we report HC3 heteroskedasticity-robust standard errors, a standard finite-sample adjustment (Appendix~B).

\begin{table}[!htbp]
\centering
\caption{Study~1: population targets vs.\ simulated performance ($\theta_0 = 2.00$). Single sample $n = 2{,}000$; Monte Carlo $B = 100$, $n = 1{,}000$ per cohort. Coverage is the share of 95\% confidence intervals containing $\theta_0 = 2.00$.}
\label{tab:study1}
\resizebox{\linewidth}{!}{%
\begin{tabular}{@{}lcccccc@{}}
\toprule
\textbf{Estimator} & \textbf{Population target} & \textbf{Single ($n{=}2{,}000$)} & \textbf{MC mean} & \textbf{MC bias} & \textbf{RMSE} & \textbf{95\% coverage} \\
\midrule
RQ1: Marginal OLS / Pearson & $5.000$ & $4.973$ (SE $0.057$) & $5.010$ & $+3.010$ & $3.011$ & $0\%$ \\
RQ2a: Linear OLS (FWL)      & $3.439$ & $3.439$ (SE $0.107$) & $3.429$ & $+1.429$ & $1.440$ & $0\%$ \\
RQ2b: Cross-fitted DML      & $2.000$ & $1.946$ (SE $0.070$) & $2.040$ & $+0.040$ & $0.106$ & $92\%$ \\
\bottomrule
\end{tabular}%
}
\end{table}

In the illustrative cohort ($n = 2{,}000$), the marginal slope is $4.97$ points per hour ($r = 0.89$); across $100$ replications it averages $5.01$, against a true effect of $2.00$ (Table~\ref{tab:study1}). As a description, this number is accurate: students who study one hour more do score about five points higher. Read as the return to studying, it overstates the effect by a factor of more than two. Adding motivation as a linear control roughly halves the error, bringing the average estimate to $3.43$, but none of the $100$ linear-OLS confidence intervals contains $2.00$. The error comes from a misspecified functional form rather than from sampling noise, so a larger sample would only narrow the interval around the wrong value ($3.44$). Cross-fitted DML removes the remaining bias. It averages $2.04$, its RMSE is about one-fourteenth that of linear OLS ($0.106$ vs.\ $1.440$), and its coverage of $92\%$ is close to the nominal $95\%$ given a Monte Carlo standard error of about two percentage points.

\begin{figure}[!htbp]
  \centering
  \includegraphics[width=0.96\linewidth]{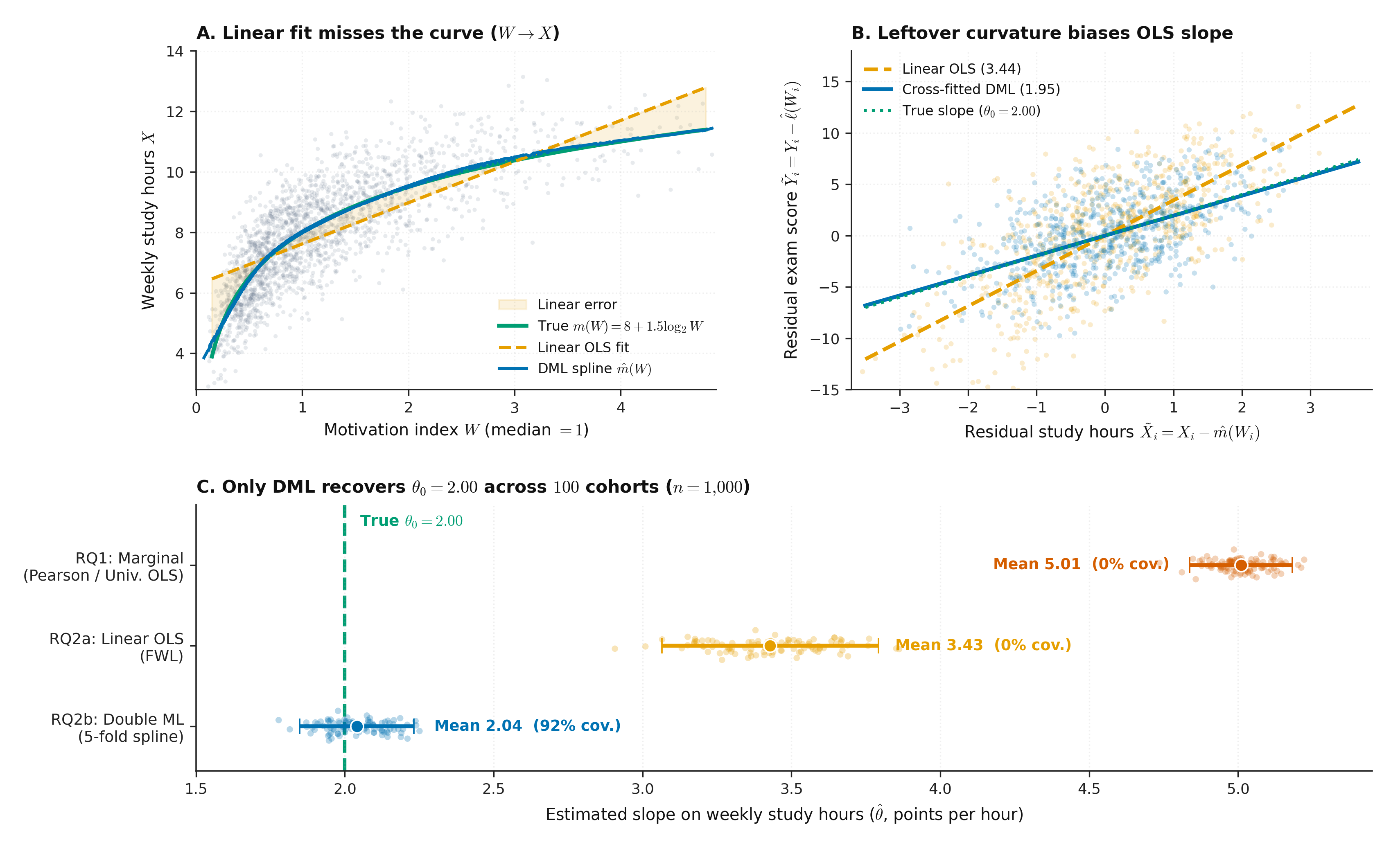}
  \caption{\textbf{DML removes nonlinear confounding bias that linear OLS leaves behind.} \textbf{(A)} Weekly study hours rise steeply at low motivation and flatten at high motivation ($m(W) = 8 + 1.5\log_2 W$); a straight line underfits moderate motivation and overfits high motivation. \textbf{(B)} After removing motivation, linear OLS residuals still tilt upward ($3.44$), whereas cross-fitted DML residuals match the true slope ($\theta_0 = 2.00$). \textbf{(C)} Across $100$ simulated cohorts ($n = 1{,}000$), DML centers on $2.00$ ($92\%$ coverage), while the marginal and linear OLS intervals fail to cover $2.00$ in every cohort ($0\%$ coverage).}
  \label{fig:study1}
\end{figure}

Linear control leaves nearly half the bias in place because study time cannot grow without limit as motivation rises. Students face fixed schedules, competing courses, and fatigue \citep{eccles2020expectancy}, so hours climb steeply at low motivation and flatten at high motivation (Figure~\ref{fig:study1}A). A straight line therefore underestimates expected hours for moderately motivated students and overestimates them for highly motivated students. Exam scores bend in the same concave direction, so the leftover curvature appears in both residuals and pushes the linear-OLS slope up to $3.44$ (Figure~\ref{fig:study1}B). Once the cross-fitted spline captures the bend, the residual slope in this cohort falls to $1.95$, and across repeated cohorts the estimates center on the true value of $2.00$ (Figure~\ref{fig:study1}C). This result concerns estimation accuracy when $W$ is the only confounder. It assumes a constant return to study time and no unmeasured confounding.

\begin{figure}[!htbp]
  \centering
  \includegraphics[width=0.92\linewidth]{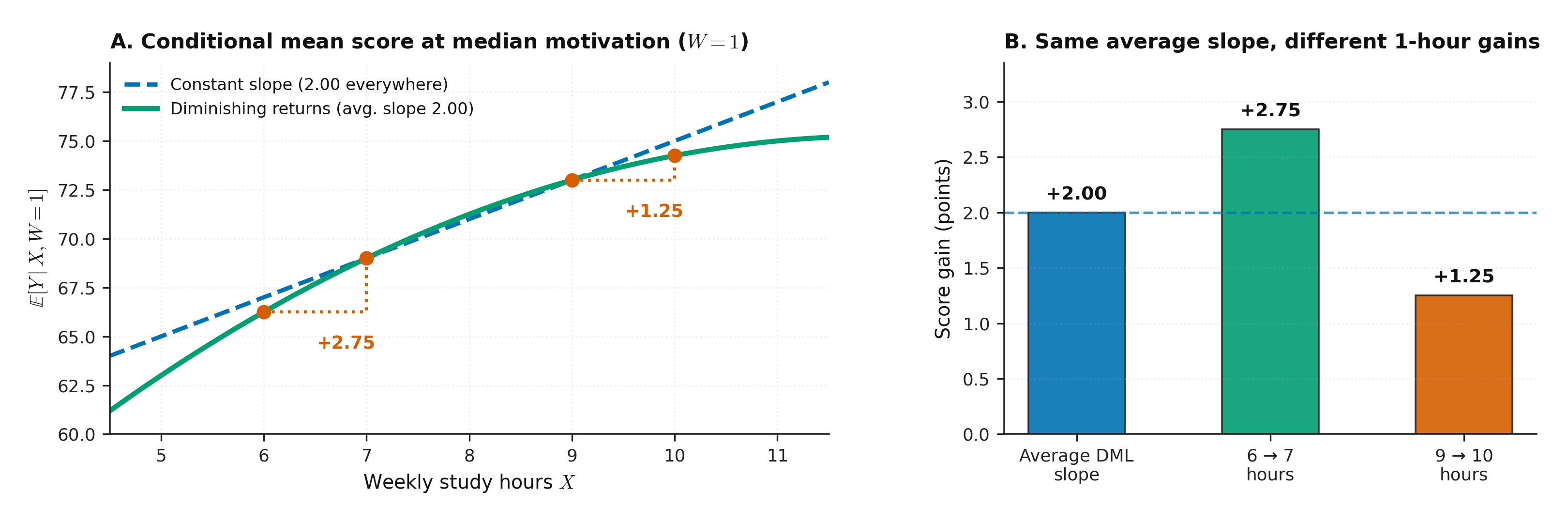}
  \caption{\textbf{A single unbiased average slope can hide diminishing returns.} \textbf{(A)} Conditional mean exam scores at median motivation ($W = 1$) under a constant-slope rule (dashed) and a diminishing-returns rule (solid). \textbf{(B)} Both rules share the same population average slope ($2.00$ points/hour), yet adding one hour yields $+2.75$ points at $6 \to 7$ hours versus $+1.25$ points at $9 \to 10$ hours.}
  \label{fig:single_slope}
\end{figure}

An unbiased slope still answers an average question. Extra study hours may help struggling students master core material, while students who already study a lot run into fatigue and exam ceilings \citep{cooper2006does,stinebrickner2008causal}. To show what a single coefficient can hide, we change only the score rule so that returns diminish with hours: $Y^\star = Y - \frac{1}{4}[(X - 8)^2 - 1]$. At median motivation ($W = 1$), the population average DML slope remains $2.00$ points per hour, but moving from $6$ to $7$ hours adds $2.75$ points and moving from $9$ to $10$ hours adds only $1.25$ (Figure~\ref{fig:single_slope}). The DML slope is a valid variance-weighted summary \citep{vansteelandt2022assumption}, but advice to an individual student should rely on local contrasts at that student's current level.

\clearpage

\section{Simulation Study 2: Identification (RQ3)}

Study~1 showed that DML solves the estimation problem when $W$ is the only confounder. The remaining question is whether an adviser can treat a nearly unbiased adjusted slope as a causal effect. Study~2 shows that the data alone cannot settle this. We construct three structural models that respect temporal order (the exam $Y$ always comes after the study period $X$) and that all generate the same trivariate Gaussian distribution $(W, X, Y)^\top \sim \mathcal{N}(\boldsymbol{\mu}, \boldsymbol{\Sigma})$ with
\begin{equation}
  \boldsymbol{\mu} = \begin{pmatrix} 0 \\ 8 \\ 75 \end{pmatrix}, \qquad
  \boldsymbol{\Sigma} = \begin{pmatrix} 1.00 & 1.50 & 9.50 \\ 1.50 & 3.25 & 16.25 \\ 9.50 & 16.25 & 103.25 \end{pmatrix}. \label{eq:sim2_sigma}
\end{equation}

\textbf{Model A: Prior motivation (confounding, $t_W < t_X < t_Y$).}
Generate $W \sim \mathcal{N}(0, 1)$, then
\begin{equation}
  X = 8 + 1.5W + \eta, \quad \eta \sim \mathcal{N}(0, 1), \qquad
  Y = 59 + 2X + 6.5W + \varepsilon, \quad \varepsilon \sim \mathcal{N}(0, 9). \label{eq:worldA}
\end{equation}
Baseline motivation drives both $X$ and $Y$. Setting $X = x$ leaves prior motivation unchanged, so each extra hour raises expected score by $\mathbf{+2.00}$ points. Adjusting for $W$ is required.

\textbf{Model B: Later motivation (mediation, $t_X < t_W < t_Y$).}
Study practice comes first and builds mid-term motivation $W$ before the exam. Generate $X \sim \mathcal{N}(8, 3.25)$, then
\begin{equation}
  W = \frac{1.5}{3.25}(X - 8) + e_W, \quad \mathrm{Var}(e_W) = 0.3077, \qquad
  Y = 59 + 2X + 6.5W + \varepsilon. \label{eq:worldB}
\end{equation}
An extra hour raises $Y$ directly by $2.0$ and indirectly via $W$ by $6.5 \times (1.5/3.25) = 3.0$, giving a total causal effect of $\mathbf{+5.00}$ points. Adjusting for $W$ blocks the mediated path and recovers only the direct part ($2.0$); here the marginal slope equals the total effect.

\textbf{Model C: Unmeasured prior preparation $U$ ($t_W < t_X < t_Y$, no $X \to Y$).}
Motivation again precedes study, but an unrecorded factor $U$ (e.g., prerequisite mastery) drives both $X$ and $Y$, while logged study hours have no effect on scores. Generate independent $W \sim \mathcal{N}(0, 1)$, $U \sim \mathcal{N}(0, 0.5)$, $e_X \sim \mathcal{N}(0, 0.5)$, and $e_Y \sim \mathcal{N}(0, 5)$, then
\begin{equation}
  X = 8 + 1.5W + U + e_X, \qquad
  Y = 75 + 9.5W + 4U + e_Y. \label{eq:worldC}
\end{equation}
Direct calculation gives $\mathrm{Var}(X \mid W) = 1$, $\mathrm{Cov}(X, Y \mid W) = 4(0.5) = 2$, and $\mathrm{Var}(Y \mid W) = 16(0.5) + 5 = 13$, matching \eqref{eq:sim2_sigma}. Because $X$ does not appear in the $Y$ equation, the true causal effect is $\mathbf{0.00}$.

\begin{table}[!htbp]
\centering
\caption{Study~2: identical observational statistics, different causal effects ($n = 3{,}000$ per world).}
\label{tab:study2}
\resizebox{\linewidth}{!}{%
\begin{tabular}{@{}llccccc@{}}
\toprule
\textbf{Causal model} & \textbf{Time order} & \textbf{Pearson $r$} & \textbf{Marginal} & \textbf{Adjusted} & \textbf{True ATE} & \textbf{Valid analysis} \\
\midrule
A: Prior motivation (confounder) & $t_W < t_X < t_Y$ & $0.889$ & $5.02$ & $2.01$ & $+2.00$ & Adjust for $W$ \\
B: Later motivation (mediator)   & $t_X < t_W < t_Y$ & $0.891$ & $5.04$ & $2.00$ & $+5.00$ & Do not adjust for $W$ \\
C: Unmeasured preparation $U$    & $t_W < t_X < t_Y$ & $0.892$ & $5.01$ & $1.92$ & $0.00$  & Neither; $U$ unobserved \\
\bottomrule
\end{tabular}%
}
\end{table}

\begin{figure}[!htbp]
  \centering
  \includegraphics[width=0.96\linewidth]{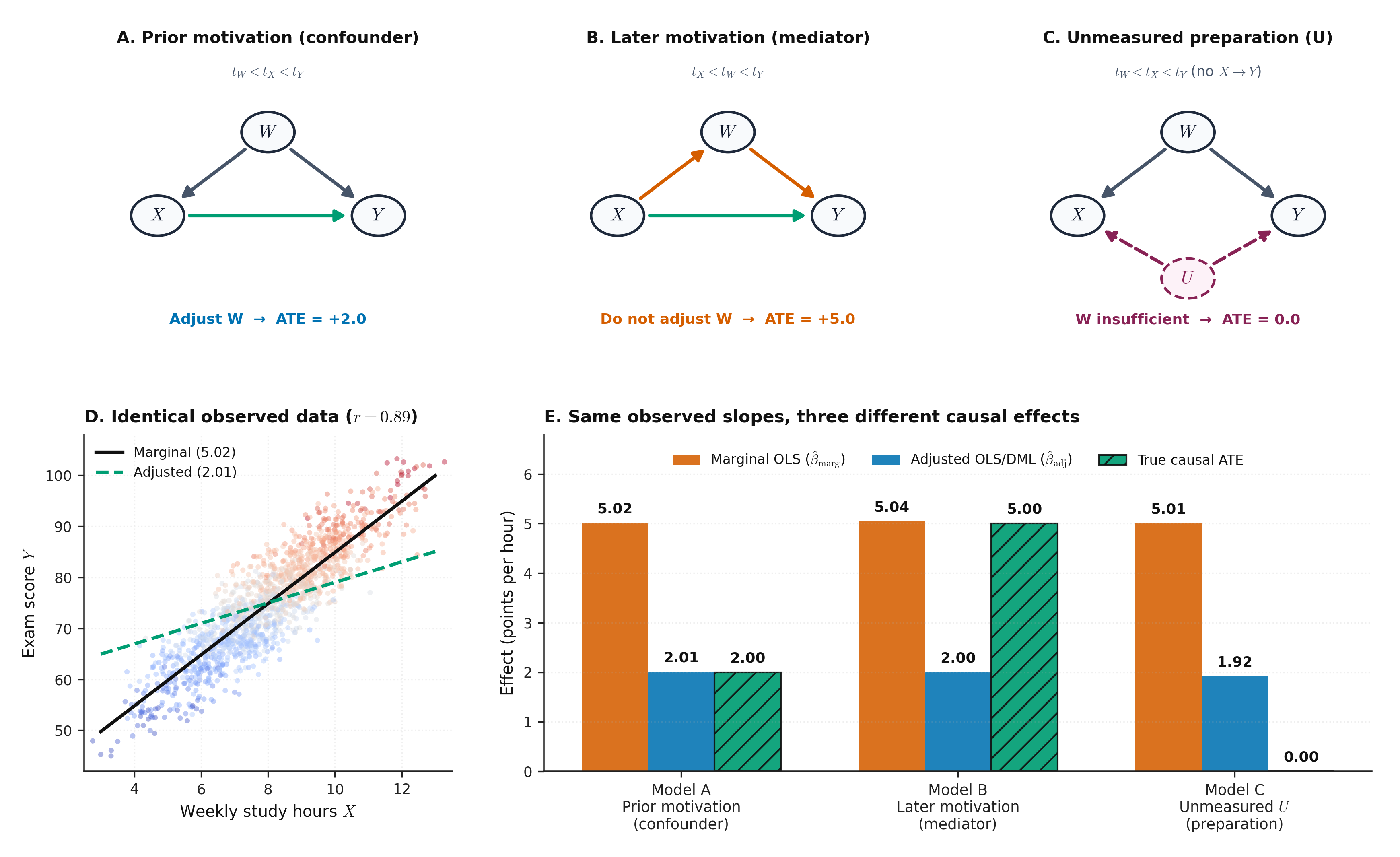}
  \caption{\textbf{Three temporally valid causal graphs produce the same observational data but different causal effects.} \textbf{(A--C)} Three causal mechanisms obeying $t_X < t_Y$: prior motivation confounding (A), later motivation mediation (B), and unmeasured prior preparation $U$ (C). \textbf{(D)} All three generate the same joint distribution $P(W, X, Y)$ ($r = 0.89$, marginal slope $\approx 5.0$, adjusted slope $\approx 2.0$; two-sample KS $p > 0.48$). \textbf{(E)} The same observational slopes correspond to true causal effects of $+2.00$, $+5.00$, and $0.00$.}
  \label{fig:study2}
\end{figure}

The three models produce data that cannot be told apart. In samples of $3{,}000$ students, each model gives a correlation of about $0.89$, a raw slope of about $5.0$, and an adjusted slope of about $2.0$. Two-sample Kolmogorov--Smirnov (KS) tests detect no difference between models ($p = 0.991$ for study time, A vs.\ B; $p = 0.482$ for scores, A vs.\ C; Table~\ref{tab:study2} and Figure~\ref{fig:study2}D). The policy conclusions, however, differ (Figure~\ref{fig:study2}E).

Each model describes a plausible educational process. If baseline motivation was measured at the start of term and captures the common causes of effort and achievement (Model~A), the adjusted slope of $2.01$ is the return to an extra hour \citep{eccles2020expectancy}. If early structured practice builds competence and raises mid-semester motivation (Model~B; \citealp{ryan2000self}), holding $W$ fixed removes the $3.0$-point indirect effect and understates the total effect of $5.0$. In this model the marginal slope, not the adjusted one, answers the policy question. Model~C is harder to rule out. Even when survey dates show that motivation came first, which excludes Model~B, an unmeasured factor such as prerequisite mastery or private tutoring can generate the whole $2.0$-point adjusted slope while the logged hours themselves have no effect on scores \citep{cinelli2022crash}. Because the three models imply the same distribution $P(W, X, Y)$, no sample size or learner can distinguish them. Choosing among them requires information from outside the table: when each variable was measured, theory that justifies the adjustment set, and sensitivity analysis for plausible unmeasured confounders.

\clearpage

\section{Reporting Protocol and Discussion}

\subsection{A Reporting Checklist}

Returning to the committee from Section~1, Table~\ref{tab:protocol} summarizes what Studies~1 and~2 imply for reporting. The aim is to avoid moving directly from a correlation or a SHAP plot to a policy recommendation. Each row pairs an output with the claim it can support:
\begin{enumerate}
  \setlength{\itemsep}{2pt}
  \item \textbf{Separate prediction from effect estimation.} State explicitly whether the goal is forecasting outcomes, describing adjusted associations, or evaluating an intervention \citep{shmueli2010explain}.
  \item \textbf{Report all three estimates (RQ1, RQ2a, RQ2b).} Presenting marginal, linear-adjusted, and DML estimates together shows how much of the raw association survives adjustment and whether linear controls miss nonlinear confounding, as in Table~\ref{tab:study1}. Where curvature in $X$ is plausible, supplement the single slope with local contrasts (Figure~\ref{fig:single_slope}).
  \item \textbf{Draw the graph before choosing controls.} Use measurement dates and educational theory to separate confounders from mediators and colliders \citep{cinelli2022crash,weidlich2024causal}; in Study~2, adjusting for the mediator in Model~B and omitting the confounder in Model~A each produce an error of about $3$ points.
  \item \textbf{State untestable assumptions plainly.} When making a causal claim (RQ3), define the intervention on $X$ precisely, verify overlap, and discuss plausible unmeasured confounders $U$. For non-manipulable attributes such as SES or gender, frame estimates as disparity contrasts or gap-closing targets \citep{lundberg2024gap}.
\end{enumerate}

\begin{table}[!htbp]
\centering
\caption{Reporting checklist for observational educational data.}
\label{tab:protocol}
\begin{tabularx}{\linewidth}{@{}l>{\raggedright\arraybackslash}p{3.4cm}>{\raggedright\arraybackslash}p{4.3cm}X@{}}
\toprule
\textbf{Step} & \textbf{Question} & \textbf{What to report} & \textbf{Check or assumption} \\
\midrule
RQ1 & What is the raw association? & Pearson $r$, univariate slope with CI, scatter plot. & Label as unadjusted; avoid causal verbs. \\
\addlinespace[2pt]
RQ2a & What remains after linear adjustment? & Multivariate OLS slope with CI; FWL residual plot. & Compare against RQ1; inspect residual curvature. \\
\addlinespace[2pt]
RQ2b & What remains after flexible adjustment? & Cross-fitted DML slope, SE, learner, and fold count. & Check overlap; report local contrasts if $X$ effects curve. \\
\addlinespace[2pt]
RQ3 & When is the number causal? & Potential outcome target, DAG, adjustment set, assumptions. & Verify temporal order; discuss unmeasured confounding $U$. \\
\bottomrule
\end{tabularx}
\end{table}

\subsection{Limitations and Conclusion}

Our simulations are intentionally stylized: a single scalar covariate, independent sampling, Gaussian errors, and error-free measurement. Real educational tables feature school and classroom clustering (requiring cluster-aware sample splitting and standard errors), missing data, and measurement error in self-reported motivation or study time. These features complicate estimation in finite samples, but they do not change the distinction between the three questions.

In Study~1, the move from $5.00$ to $3.44$ to $2.00$ is a matter of \textit{estimation}: flexible cross-fitted adjustment removes bias from observed nonlinear confounding. In Study~2, the same adjusted value of $2.00$ corresponds to causal effects of $+2.00$, $+5.00$, or $0.00$, which is a matter of \textit{identification}: the data cannot determine causal direction or rule out unmeasured common causes. We recommend that empirical studies report all three steps and state which question each estimate answers.

\appendix

\section{Proofs}

\subsection*{A.1 Pearson Correlation Equals Univariate OLS}
Write $\tilde{X}_i = X_i - \bar{X}$ and $\tilde{Y}_i = Y_i - \bar{Y}$. Then $\hat{\beta}_{\mathrm{marg}} = \widehat{\mathrm{Cov}}(X, Y)/\widehat{\mathrm{Var}}(X)$ while $r_{XY} = \widehat{\mathrm{Cov}}(X, Y)/(s_X s_Y)$, so $\hat{\beta}_{\mathrm{marg}} = r_{XY}(s_Y/s_X)$. With an intercept, the residual sum of squares satisfies $\sum_i e_i^2 = (1 - r_{XY}^2)\sum_i \tilde{Y}_i^2$, so the squared slope $t$-statistic is $t^2 = r_{XY}^2(n-2)/(1 - r_{XY}^2)$, matching the Pearson test statistic.

\subsection*{A.2 Omitted-Variable Bias}
Under \eqref{eq:dgp_x}--\eqref{eq:dgp_y}, iterated expectations give $\mathrm{Cov}(\eta, h(W)) = \mathbb{E}[\mathbb{E}[\eta \mid W]h(W)] = 0$ and $\mathrm{Cov}(X, \varepsilon) = \mathbb{E}[X\,\mathbb{E}[\varepsilon \mid X, W]] = 0$. Hence $\mathrm{Cov}(X, Y) = \theta_0\mathrm{Var}(X) + \mathrm{Cov}(m(W), h(W))$, and dividing by $\mathrm{Var}(X)$ gives \eqref{eq:ovb}.

\subsection*{A.3 FWL and Residual Bias of Linear OLS}
Write $Y = Z\gamma + \theta X + e$ with $Z = (1, W)$. Solving the normal equation $Z^\top Z\gamma + Z^\top X\theta = Z^\top Y$ for $\gamma$ and substituting into $X^\top Z\gamma + X^\top X\theta = X^\top Y$ gives $X^\top M_Z X\,\hat{\beta}_{\mathrm{OLS}} = X^\top M_Z Y$, where $M_Z = I - Z(Z^\top Z)^{-1}Z^\top$ is symmetric and idempotent. Setting $\tilde{X} = M_Z X$ and $\tilde{Y} = M_Z Y$ gives \eqref{eq:master} with \eqref{eq:fwl}. Under \eqref{eq:decomp}, $M_Z$ removes $m_{\mathrm{lin}}$ and $h_{\mathrm{lin}}$, yielding \eqref{eq:ols_bias}.

\subsection*{A.4 DML Orthogonality and Variance}
Let $\tilde{X}_0 = X - m(W) = \eta$ and $\tilde{Y}_0 = Y - \ell(W) = \theta_0 \tilde{X}_0 + \varepsilon$, with score $\psi(Z; \theta, \tilde{m}, \tilde{\ell}) = (Y - \tilde{\ell}(W) - \theta(X - \tilde{m}(W)))(X - \tilde{m}(W))$. At the true $(m, \ell)$, $\mathbb{E}[\psi] = \mathbb{E}[\varepsilon \tilde{X}_0] = 0$. Perturbing $\tilde{\ell} = \ell + \tau \delta_\ell$ and $\tilde{m} = m + \tau \delta_m$ gives
$$\left.\frac{\partial}{\partial \tau}\,\mathbb{E}\bigl[\psi(Z; \theta_0, m, \ell + \tau \delta_\ell)\bigr]\right|_{\tau=0} = -\mathbb{E}[\delta_\ell(W)\,\tilde{X}_0] = 0,$$
$$\left.\frac{\partial}{\partial \tau}\,\mathbb{E}\bigl[\psi(Z; \theta_0, m + \tau \delta_m, \ell)\bigr]\right|_{\tau=0} = \theta_0\,\mathbb{E}[\delta_m(W)\,\tilde{X}_0] - \mathbb{E}[\delta_m(W)\,\varepsilon] = 0,$$
since $\mathbb{E}[\tilde{X}_0 \mid W] = 0$ and $\mathbb{E}[\varepsilon \mid W] = 0$. First-order nuisance errors therefore cancel. With $K$-fold cross-fitting and standard product-rate conditions, $\sqrt{n}(\hat{\theta}_{\mathrm{DML}} - \theta_0) \xrightarrow{d} \mathcal{N}(0, \sigma^2)$ with $\sigma^2 = \mathbb{E}[\tilde{X}_0^2 \varepsilon^2]/(\mathbb{E}[\tilde{X}_0^2])^2$, estimated by \eqref{eq:dml_var} \citep{chernozhukov2018double}.

\subsection*{A.5 Backdoor Adjustment}
Under Assumptions~1--3 of Section~4.4,
$$\mathbb{E}[Y(x)] = \mathbb{E}_W\bigl[\mathbb{E}[Y(x) \mid W]\bigr] = \mathbb{E}_W\bigl[\mathbb{E}[Y(x) \mid X = x, W]\bigr] = \mathbb{E}_W\bigl[\mathbb{E}[Y \mid X = x, W]\bigr],$$
which equals $\theta_0 x + \mathbb{E}[h(W)]$ under \eqref{eq:dgp_y}, yielding \eqref{eq:gformula}.

\section{Simulation Details}

Study~1 uses $n = 2{,}000$ (seed $2026$) for the illustrative cohort and $B = 100$ replications of $n = 1{,}000$ (seeds $1000$--$1099$) for the Monte Carlo study. DML uses five-fold cross-fitting with natural cubic splines (seven quantile knots, ridge penalty $10^{-3}$); OLS uses HC3 robust standard errors and $1.96\,\widehat{\mathrm{SE}}$ intervals. Study~2 draws $n = 3{,}000$ observations per world (seed $2026$) under \eqref{eq:worldA}--\eqref{eq:worldC}. All computations were executed in Python~3 with NumPy and SciPy.

\end{document}